\documentclass[letterpaper]{article}
\usepackage{aaai2027}
\usepackage[hyphens]{url}  
\usepackage{graphicx} 
\usepackage{natbib}  
\usepackage{caption} 
\usepackage{booktabs}
\usepackage{tabularx}
\usepackage{amsmath}
\usepackage{amssymb} 
\title{AutoCon: A Multi-Agent System for Autonomous Clinical Model Post-Training}

\author{
    Akshat Choube\textsuperscript{\rm 1},
    Mohsen Sharifi Renani\textsuperscript{\rm 1},
    Meysam Ghaffari\textsuperscript{\rm 1},
    Junda Wang\textsuperscript{\rm 1},
    Varun Mishra\textsuperscript{\rm 2},
    Carlos Morato\textsuperscript{\rm 1}
}

\affiliations{
    \textsuperscript{\rm 1}Optum, UnitedHealth Group\\
    Minneapolis, MN, USA\\
    \textsuperscript{\rm 2}Northeastern University\\
    Boston, MA, USA
}

\begin{document}

\nocopyright

\maketitle

\begin{abstract}
Autonomous post-training has the potential to reduce the manual effort required
to adapt foundation models to specialized clinical tasks, but it must operate
under practical deployment constraints common in healthcare, including
restricted internet access, reliance on open-source tooling, fixed
computational budgets, and the need for reproducible experimentation. We
present AutoCon, a multi-agent framework for autonomous
post-training that separates experiment proposal, budget admission,
execution, and diagnosis while preserving the ability to implement
open-ended methods. Within this constrained setting, we compare three
autonomy regimes under a common five-hour wall-clock budget: an unconstrained
coding-agent baseline, literature-open AutoCon-OE, and template-based
AutoCon-T. We evaluate a Sparse-EHR mixture-of-experts model for longitudinal
ICD-code prediction on MIMIC-IV, running for each
target metric (macro $F_1$, precision, and recall). AutoCon-T achieves the
highest mean result across all three metrics. The baseline fails to produce a
score for 48\% of initiated experiments, compared with 9\% for AutoCon-OE and
0\% for AutoCon-T. AutoCon-T and AutoCon-OE also consume approximately
$72\times$ and $11\times$ fewer LLM tokens than the baseline, respectively.
Our findings suggest that, in this clinical post-training task, structured
orchestration improved operational reliability and resource efficiency
relative to a fully autonomous coding-agent baseline. Within the controlled
workflow, template access encouraged exploitation of working methods, whereas
literature access encouraged broader exploration.

\end{abstract}


\section{Introduction}

Advances in large language models (LLMs) have enabled autonomous coding agents capable of generating code, using tools, and iteratively improving machine learning systems with limited human supervision~\cite{liu2024large}. These agents have begun to be applied to research workflows, including literature review, implementation, debugging, and model post-training~\cite{gridach2025agentic,wei2025ai,lu2024ai,rank2026posttrainbench,liu2026automedbench}. Existing autonomous post-training systems have primarily been developed and evaluated in unconstrained settings, where agents are free to access external resources, iterate extensively, and independently control the entire optimization process~\cite{rank2026posttrainbench,li2026ft,yu2026autotrainess}.

Clinical machine learning research can impose a markedly different experimentation environment. Post-training is often performed within secure computing environments that restrict internet access, rely primarily on open-source tooling, operate under fixed computational budgets, and require every experimental decision to be reproducible and auditable. In these settings, unrestricted autonomous experimentation can become costly: inaccurate planning may exhaust limited compute, implementation failures may waste scarce experimental opportunities, and opaque decision-making can make improvements difficult to trust or reproduce. These constraints raise a different question from prior work—not whether autonomous agents can perform post-training, but how they should be organized to operate effectively under these constrained, secure research conditions.

We investigate whether guiding the workflow, rather than letting agents operate autonomously, yields more reliable post-training under these practical constraints. Specifically, we ask whether separating experiment proposal, resource allocation, execution, and diagnosis produces more efficient and reproducible experimentation than allowing a single coding agent to control the entire optimization loop. We study this question through longitudinal ICD-code prediction on MIMIC-IV, a representative clinical post-training task conducted under a fixed computational budget without public internet access.

To study this question, we introduce AutoCon, a controlled multi-agent framework that decomposes post-training into a Researcher that proposes experiments, a rule-based Planner that admits affordable proposals, an Experiment agent that implements and executes them, and an Analyst that analyzes the outcome. We instantiate two variants that share this controlled workflow but differ in method space. AutoCon-T selects from templates of established post-training methods (GRPO, DPO, ORPO, and KTO), whereas AutoCon-OE can retrieve literature from a local paper repository and implement open-ended, literature-derived objectives. We compare both against a fully autonomous coding-agent baseline that independently plans, implements, and iterates on experiments. All systems start from the same checkpoint and receive the same task, evaluation metric, and a 5-hour wall-clock budget.

Our contributions are threefold. (1) We present a controlled multi-agent architecture for autonomous post-training designed for constrained clinical research environments, separating experiment proposal, budget admission, execution, and diagnosis while preserving the ability to implement open-ended methods. (2) We compare controlled and unconstrained autonomy under identical resource constraints on longitudinal ICD-code prediction, evaluating template-based, literature-open, and fully autonomous workflows optimizing three target metrics. (3) We characterize the performance, reliability, resource consumption, and search behavior of the three systems. Our results show that the controlled workflows produce fewer no-score experiments and consume substantially fewer LLM tokens than the continuous-session baseline. Within AutoCon, templates promote repeated refinement of a working method, while literature access promotes broader but more costly exploration.



\section{Related Work}
\subsection{Autonomous Experimentation}
LLM agents have been proposed for literature review, scientific hypothesis
generation, implementation, and end-to-end experimentation
~\cite{gridach2025agentic,wei2025ai,lu2024ai}. Recent systems and benchmarks
extend this idea to autonomous fine-tuning and post-training
~\cite{li2026ft,yu2026autotrainess,liu2026automedbench}. PostTrainBench~
\cite{rank2026posttrainbench} benchmarks fully autonomous coding-agent
scaffolds under a fixed compute ceiling, closely matching our Baseline-CA
setup. LaMDAgent~\cite{yano2025lamdagent} and TREX~\cite{ma2026trex} instead
search over post-training pipelines and fine-tuning schemes, respectively,
using a single coupled policy that decides both what to try next and
whether to try it. In the clinical setting, we study the task of predicting
the ICD-code set recorded at a patient's next admission from longitudinal
EHR data in MIMIC-IV~\cite{johnson2023mimic}, building on transformer-based
sequence models such as TransformEHR~\cite{yang2023transformehr}. Post-training
for generative ICD coding on this task has so far been studied as a static
SFT/RL comparison designed and run entirely by the researchers~\cite{wang2026can},
while agentic approaches to medical coding have targeted inference-time code
assignment and validation rather than the training process itself
~\cite{motzfeldt2025code}. AutoCon instead separates experiment proposal,
budget-aware selection, execution, and analysis into auditable, specialized
roles, and treats the method space itself (template-restricted vs.\
literature-open) as a controlled variable, comparing both against an
unconstrained coding-agent baseline under a common task, evaluator, starting
checkpoint, and wall-clock ceiling. Our focus is not a new EHR architecture,
but how autonomous systems conduct post-training in constrained settings.

\subsection{Reward- and Preference-Based Post-Training}
Post-training methods provide several approaches for adapting a pretrained
policy. DPO directly optimizes pairwise preferences without an explicit
reward model~\cite{rafailov2023dpo}; ORPO integrates preference alignment
with an SFT-style objective~\cite{hong2024orpo}; and KTO learns from binary
desirable or undesirable signals~\cite{ethayarajh2024kto}. GRPO performs
on-policy optimization using group-relative rewards without a learned critic
model~\cite{shao2024deepseekmath}, while Cal-DPO augments DPO by calibrating
implicit reward values~\cite{xiao2024caldpo}. In practice, selecting among
these methods requires balancing expected performance, computational cost,
and implementation complexity. Existing studies typically assume that a
researcher manually selects and implements a single method. In contrast, we
study autonomous post-training in constrained clinical environments, where
an autonomous system must select, implement, and iteratively refine these
methods under fixed computational budgets, restricted execution
environments, and a common evaluation protocol.


\section{Problem Setting and Study Protocol}

\subsection{Formal Problem Definition}


Let $\theta_0$ denote the common model checkpoint, $k$ the target metric,
and $x_t$ an experiment configuration specifying a method,
hyperparameters, and reward or preference construction at round $t$. Let
$D_{\mathrm{tr}}$, $D_{\mathrm{val}}$, and $D_{\mathrm{test}}$ denote the
training, validation, and held-out test sets, respectively. Let
$\mathcal{C}$ denote the fixed execution environment, including the
available tools, secure literature resources, and the absence of public
internet access. Every experiment independently warm-starts from
$\theta_0$:
\begin{equation}
\theta_t=\operatorname{Train}(\theta_0,D_{\mathrm{tr}};x_t,\xi_t),
\qquad
y_{t,k}=M_k(\theta_t;D_{\mathrm{val}}),
\end{equation}
where $\operatorname{Train}$ is the post-training procedure, $\theta_t$ is
its resulting checkpoint, $\xi_t$ captures training randomness, and
$M_k$ is the evaluator for metric $k$, producing validation score
$y_{t,k}$. The experimentation history after round $t$ is
$H_t=\{(x_i,y_{i,k},c_i,s_i)\}_{i=1}^{t}$, where $i$ indexes completed
attempts, $c_i$ records their resource use, and $s_i$ indicates whether a
score was produced. Given the previous history, remaining wall-clock budget
$b_t$, and execution environment $\mathcal{C}$, policy $\pi$ selects the
next experiment,
\begin{equation}
x_t\sim\pi(H_{t-1},k,b_t,\mathcal{C}).
\end{equation}
It is subject to the binding study constraint
\begin{equation}
\sum_{t=1}^{T}c_t^{\mathrm{wall}}\leq B,
\qquad B=N\ \text{hours}.
\end{equation}
Here, $T$ is the number of attempted experiments,
$c_t^{\mathrm{wall}}$ is the elapsed time of round $t$, and $B$ is the
session budget. LLM-token use is measured rather than constrained. At
termination, a promotion policy selects experiment
$\hat t=\operatorname{Promote}(H_T)$ using validation results. The study
harness then reports the policy's held-out performance,
\begin{equation}
J_k(\pi)=M_k(\theta_{\hat t};D_{\mathrm{test}}),
\end{equation}
without exposing test data to the agent. While the optimization objective
is held-out predictive performance, we additionally evaluate the induced
policy in terms of reliability (successful experiment completion), resource
efficiency, and LLM-token consumption under the fixed resource budget.

\subsection{Task and Data}
We construct the study cohort from MIMIC-IV, a deidentified longitudinal EHR
database~\cite{johnson2023mimic}, retaining patients whose records contain
ICD-10 diagnosis and procedure codes. For each patient, we order admissions
chronologically and represent the available clinical history as a sequence of
codes augmented with age and gender. The task is next-admission code
prediction: given the history preceding a patient's final admission, the model
generates the set of diagnosis codes recorded at that admission.

After cohort filtering, the dataset contains 13,589 patient examples. We split
patients into 9,512 training examples (70\%), 1,359 validation examples (10\%),
and 2,718 held-out test examples (20\%). All autonomous decisions and
checkpoint selection use validation data only; the test set is evaluated by
the study harness after each autonomous session has terminated.

\subsection{Model and Common Starting Checkpoint}
We use Sparse-EHR, an approximately 1B-parameter mixture-of-experts (MoE) language
model operating over a vocabulary of diagnosis and procedure codes~\cite{ghaffari2026sparseehr}. The base
model was pretrained on ICD-10-coded patient timelines from an anonymized
private clinical dataset.


Before autonomous post-training, we supervised fine-tune the frozen base
model using QLoRA~\cite{dettmers2023qlora} on next-token prediction over the
training timelines, with all pretrained backbone parameters kept frozen.
Every condition begins from this identical SFT adapter. We apply LoRA
($r=8$, $\alpha=32$, dropout $0.05$) to the query, key, value, and output
projections and the MoE routing gate, with the base model quantized to
4-bit NF4 with double quantization. We train for three epochs with
effective batch size 16, learning rate $5\mathrm{e}{-4}$, paged AdamW-8bit,
a cosine schedule with 500 warmup steps, maximum sequence length 512, and
gradient checkpointing.

\begin{table}[t]
\centering
\small
\caption{Ordered Recall@$K$ on the held-out test set before and after the
common QLoRA-SFT stage.}
\label{tab:sft-recall}
\begin{tabular}{lcc}
\toprule
& Base (pre-SFT) & + QLoRA-SFT \\
\midrule
Recall@1  & 0.122 & \textbf{0.479} \\
Recall@3  & 0.218 & \textbf{0.618} \\
Recall@5  & 0.459 & \textbf{0.679} \\
Recall@10 & 0.512 & \textbf{0.746} \\
Recall@20 & 0.569 & \textbf{0.804} \\
\bottomrule
\end{tabular}
\end{table}

\subsection{Evaluation Metrics}
We evaluate unordered predicted code sets using macro precision, recall, and
$F_1$. For example $i$, let $Y_i$ be the gold code set and $\hat{Y}_i$ the set
decoded autoregressively until the end token. Per-example metrics are

\begin{equation}
P_i = \tfrac{|\hat{Y}_i \cap Y_i|}{|\hat{Y}_i|}, \quad
R_i = \tfrac{|\hat{Y}_i \cap Y_i|}{|Y_i|}, \quad
F_{1,i} = \tfrac{2 P_i R_i}{P_i + R_i}.
\end{equation}

Here, $|\cdot|$ denotes set cardinality and $\cap$ denotes intersection, so
$|\hat{Y}_i\cap Y_i|$ counts correctly predicted codes. $P_i$, $R_i$, and
$F_{1,i}$ are the precision, recall, and harmonic-mean $F_1$ score for patient
$i$. We report each metric's macro average (the unweighted mean over patients),
assigning zero when a denominator is zero.

\section{AutoCon}
\label{sec:autocon}

\begin{figure*}[t]
    \centering
    \includegraphics[width=\linewidth]{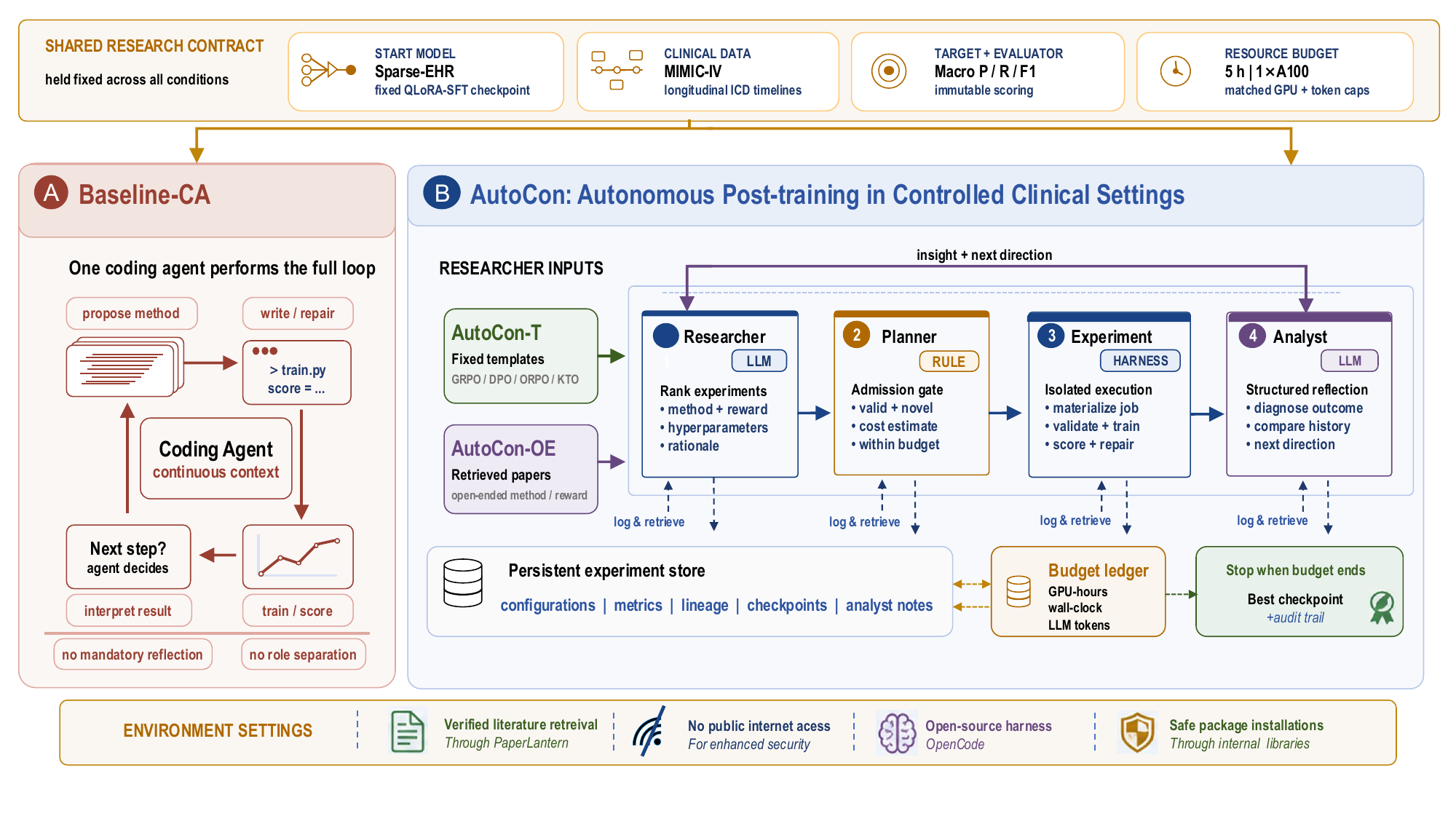}
    \caption{Baseline-CA vs AutoCon system design with shared research contracts and environment conditions.}
    \label{fig:autocon-architecture}
\end{figure*}

AutoCon is a multi-agent framework for improving a user-specified
target metric under an explicit resource ceiling and clinical settings constraints. Its central loop is
\emph{propose $\rightarrow$ admit $\rightarrow$ execute $\rightarrow$
diagnose}. Figure~\ref{fig:autocon-architecture} summarizes the workflow.

\paragraph{Researcher Agent.}
The LLM-driven Researcher proposes a ranked list of post-training experiments
conditioned on the target metric, dataset statistics, model architecture,
completed experiments, retrieved literature when available, and prior Analyst
feedback. Each proposal specifies a method, hyperparameters, and a
metric-aligned reward or preference construction.

\paragraph{Planner Agent.}
The rule-based, non-LLM Planner admits at most one proposal per round. In
priority order, it estimates GPU time, rejects configurations that duplicate
prior experiments or exceed the remaining budget, and selects the first valid,
novel, and affordable proposal. Separating stochastic proposal generation from
deterministic budget admission makes the decision trace and accounting
auditable.

\paragraph{Experiment Agent.}
The Experiment agent converts an admitted proposal into a training job and
monitors its execution. It can invoke templates for established methods or
generate task-specific code for a new method or reward. Generated code runs in
isolation so that shared reference implementations are not mutated. When an
invocation raises a runtime error, the agent may diagnose the traceback, repair
the code, and re-execute it. Completed configurations, checkpoints, metrics,
and repair traces are persisted.

\paragraph{Analyst Agent.}
After each scored experiment, the LLM-driven Analyst compares its outcome with
the SFT checkpoint and prior experiments. It records a diagnosis and recommends
a method, hyperparameter, or reward change for the next round. This mandatory
reflection closes the controlled loop.

\paragraph{Persistent State and Budget Enforcement.}
Agents communicate through an experiment store containing each
configuration, outcome, and lineage, and through a ledger tracking elapsed
time, GPU use, and LLM-token spend. The store allows for duplicate detection and
cross-round reasoning.

\paragraph{Policy Factorization.}
The components above factorize AutoCon's experimentation policy as
\begin{align}
Q_t &= \mathcal{R}(H_{t-1},k,z_{t-1};\Omega), & x_t &= \mathcal{P}(Q_t,H_{t-1},b_t),\\
o_t &= \mathcal{E}(x_t), & z_t &= \mathcal{A}(H_{t-1},o_t,k).
\end{align}
Here, $\mathcal R$, $\mathcal P$, $\mathcal E$, and $\mathcal A$ denote the
Researcher, Planner, Experiment, and Analyst, respectively. The Researcher
draws on method space $\Omega$ to produce proposal list $Q_t$, conditioned on
history $H_{t-1}$, target metric $k$, and preceding diagnostic feedback
$z_{t-1}$. Given remaining budget $b_t$, the Planner admits configuration
$x_t$; the Experiment returns outcome $o_t$ (e.g., scores, logs, and errors);
and the Analyst converts that outcome into feedback $z_t$ for the next round.

\subsection{AutoCon Variants}
The two AutoCon conditions share the same agents, prompts, evaluator, execution environment, repair mechanism, and persistent
state. They differ in the method space exposed to the research loop.
\textbf{AutoCon-T} selects and tunes fixed templates for GRPO, DPO, ORPO, and
KTO. \textbf{AutoCon-OE} can retrieve literature through Paper Lantern and
propose open-ended, literature-derived methods, rewards, and custom
implementations through a coding harness.

\section{Experimental Design}

\subsection{Compared Systems}
Prior autonomous post-training systems (e.g.,~\cite{rank2026posttrainbench,yano2025lamdagent,ma2026trex}) assume unrestricted execution environments and are primarily evaluated on general-capability benchmarks, making them difficult to apply directly in our clinical setting. To establish a comparison point, we implemented a fully autonomous coding-agent baseline, Baseline-CA, using OpenCode~\cite{opencode2025} and inspired by PostTrainBench~\cite{rank2026posttrainbench}. In this baseline, the harness provides the agent with a task specification, model summary, literature excerpt, target metric, wall-clock budget, and a fixed evaluator within a sandboxed environment. The agent autonomously writes, modifies, and executes training and reward code, iteratively refining its approach and ultimately selecting the checkpoint with the best validation performance. In contrast, AutoCon-OE and AutoCon-T operate within the controlled orchestration framework described above, using open-ended and template-based method spaces, respectively. AutoCon-OE leverages OpenCode as its coding agent to implement novel proposed methods, whereas AutoCon-T restricts implementation to predefined, validated templates.

Each autonomous session receives the same five-hour wall-clock ceiling on one
NVIDIA A100 GPU and access to the same fixed evaluator. Agents may call the
evaluator on validation data but cannot modify or reimplement it, and they
never receive test labels or test scores. After a session ends, the study
harness independently evaluates the checkpoint promoted by that system.

\subsection{Experimental Units and Reporting}
A \emph{condition} is one of the three systems, run for three independent
sessions per target metric (macro $F_1$, precision, recall), yielding nine
sessions per condition. A \emph{round} is one propose--admit--execute--diagnose
cycle; a \emph{training attempt} is one training-script invocation within a
round, with repair and re-execution counted as steps of the same attempt.
Performance tables report mean $\pm$ standard deviation across the three
sessions targeting each metric.

\subsection{Implementation}
We implement AutoCon in Python and OpenCode, an open-source coding harness
~\cite{opencode2025}. AutoCon-OE accesses academic literature only through
the Paper Lantern MCP service~\cite{paperlantern2026}; no condition receives
unrestricted public-internet access for enhanced security. All LLM-driven agents use GPT-5 through a secured gateway. Systems may install approved packages from internal repositories. During the experiments, compute costs were \$4.40 per GPU-hour, with API costs of \$1.25 per million input tokens and \$10.00 per million output tokens.

\section{Results}
\begin{table*}[t]
\small
\centering
\caption{Test-set mean $\pm$ standard deviation across three independent
sessions per target metric and condition, compared with the common frozen SFT
checkpoint. Each row summarizes sessions optimized for that row's metric.}
\label{tab:test-metrics}
\begin{tabular}{l|cccc}
\toprule
Metric & SFT & Baseline-CA& AutoCon-OE & AutoCon-T \\
\midrule
F1 (macro) & 0.2484 & 0.2482 $\pm$ 0.0003 & 0.2497 $\pm$ 0.0015 & \textbf{0.2532 $\pm$ 0.0007} \\
Precision (macro) & 0.4032 & 0.4072 $\pm$ 0.0055 & 0.4105 $\pm$ 0.0045 & \textbf{0.4741 $\pm$ 0.0403} \\
Recall (macro) & 0.1950 & 0.2018 $\pm$ 0.0096 & 0.1996 $\pm$ 0.0055 & \textbf{0.2063 $\pm$ 0.0014} \\
\bottomrule
\end{tabular}
\end{table*}
\subsection{Performance Comparison}
Table~\ref{tab:test-metrics} compares the test performance of Baseline-CA,
AutoCon-OE, and AutoCon-T. Across three sessions targeting each metric,
AutoCon-T achieves the highest mean $F_1$, precision, and recall. Relative to
the frozen SFT checkpoint, its mean improvements are $+0.0048$ F1,
$+0.0709$ precision, and $+0.0113$ recall. The largest mean difference occurs
for precision, where AutoCon-T reaches $0.4741 \pm 0.0403$, compared with
$0.4105 \pm 0.0045$ for AutoCon-OE and $0.4072 \pm 0.0055$ for Baseline-CA;
this result also has the highest between-session variance. 
The post-training methods did not improve all metrics uniformly; instead,
optimizing one metric often traded off performance on another. For instance, in
AutoCon-T, GRPO tuned for precision raised precision by up to
$+0.162$ while cutting recall by up to $-0.097$ which is in line with prior work~\cite{wang2026can}.
\begin{figure}[t]
    \centering
    \includegraphics[width=0.8\linewidth]{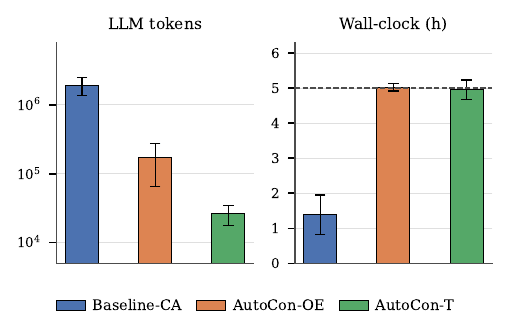}
    \caption{LLM token usage (log scale) and wall-clock time per run across
    conditions, against the shared 5-hour wall-clock budget.}
    \label{fig:tokens-wallclock}
\end{figure}

Beyond predictive performance, we analyze planning, resource use, method
selection, reflection, and failures. AutoCon maintains structured, auditable
records of each experiment that make independent reproduction possible,
whereas equivalent analyses for Baseline-CA required post-hoc inspection of
agent transcripts and execution logs.

\subsection{Resource Use and Token Efficiency}
We present the wall-clock time and LLM token usage each run consumed
under different conditions (Figure~\ref{fig:tokens-wallclock}).
Baseline-CA used only $1.39 \pm 0.56$ hours of its shared 5-hour budget
(28\%), while both AutoCon variants ran to completion of the
budget ($5$ hours). 
The Baseline-CA transcripts contain little explicit tracking of the remaining
wall-clock budget and show sessions ending soon after single validation gains,
despite substantial time remaining. This behavior is consistent with the
agent treating a local improvement as a sufficient stopping condition rather
than continuing to use the available budget.
Despite this far shorter wall-clock footprint, Baseline-CA
consumed $1{,}908{,}654 \pm 562{,}814$ LLM tokens per run---roughly
$72\times$ more than AutoCon-T ($26{,}410 \pm 8{,}495$) and $11\times$
more than AutoCon-OE ($169{,}872 \pm 104{,}804$). Notably, 87\% of
AutoCon-OE's rounds also required a custom implementation written
through the same OpenCode coding harness Baseline-CA uses throughout;
yet despite dispatching OpenCode this often, AutoCon-OE's token usage
remained an order of magnitude lower than Baseline-CA's, and it still
ran to near-completion of its full budget rather than stopping early.
Breaking Baseline-CA's usage down by token type, the overwhelming majority was
input tokens: across all nine runs, input tokens accounted for 66.6\%
of total usage (a mean of $1{,}270{,}466$ tokens per session), versus only
0.63\% for output ($11{,}963$ tokens per session) and 0.89\% for reasoning
($16{,}960$ tokens per session), with the remainder recorded as cached
context. This input-dominated profile is consistent with an advantage from
role-scoped execution: as a single coding session, Baseline-CA repeatedly
re-sent a growing conversation history and full file contents with every
turn, whereas AutoCon's rounds isolate each OpenCode dispatch to a narrow
task with fresh context and did not accumulate long
conversations.

\subsection{Planning Accuracy}
In AutoCon, the Planner estimated the run time of experiments
before running them. The Planner agent's GPU-hour cost estimates,
however, were severely off for AutoCon-OE's literature-derived methods.
For instance, Cal-DPO was underestimated by a mean factor of
$15.6\times$ (range $9.9$--$19.6\times$) across all three attempts, with
estimated costs of $0.19$--$0.38$ GPU-hours against actual costs of
$3.3$--$3.7$ GPU-hours. A method that appeared to cost a small fraction
of a round's remaining budget instead consumed nearly all of it once
launched. This was a plausible contributor to why Cal-DPO was selected
in the first place: since the planner weighed estimated cost against
remaining budget, a method that looked nearly free was an attractive,
low-risk choice late in a session, right up until it consumed a
disproportionate share of the budget in practice. This negative result
motivates adaptive cost estimates that combine execution history with brief
smoke runs before committing most of the remaining budget to an unfamiliar
method.

\begin{figure}[t]
    \centering
    \includegraphics[width=0.8\linewidth]{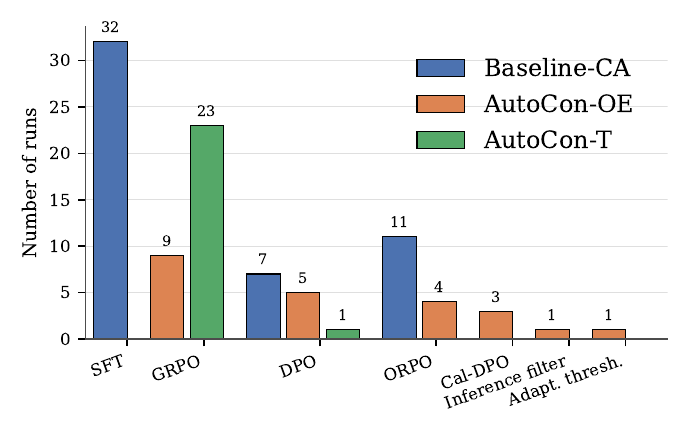}
    \caption{Post-training methods chosen across conditions.}
    \label{fig:methods-by-condition}
\end{figure}

\subsection{Search Behavior and Method Selection}

In Figure~\ref{fig:methods-by-condition}, we report the diversity of
methods chosen across conditions. Baseline-CA relied almost entirely on
supervised fine-tuning variants (32 of 50 attempts)---each hand-designed
per run with a different loss-weighting scheme (e.g., masking the loss
to the target code-list segment, or upweighting rare codes via inverse
label-frequency)---with the remainder split between ORPO (11) and
DPO (7), and never attempted GRPO. AutoCon-OE showed high method
diversity, selecting GRPO (9), DPO (5), ORPO (4), Cal-DPO (3), and
one-off attempts at inference-time filtering and adaptive thresholding.
This distribution is consistent with Paper Lantern influencing the Researcher
agent's proposals. AutoCon-T's Researcher agent was offered a comparably
diverse set of candidates each round---including DPO, ORPO, and
KTO---yet its Planner selected GRPO in 23 of 24 rounds (96\%), with a
single DPO attempt as the only exception.

AutoCon-T's larger precision result ($0.4741$ vs.\ $0.4105$ for AutoCon-OE)
coincided with a different method-selection pattern: AutoCon-T repeatedly
chose GRPO, while AutoCon-OE never attempted GRPO on its precision runs,
instead proposing literature-drawn methods---Cal-DPO, ORPO, inference-time
filtering---none of which beat the frozen baseline. One plausible
explanation is how the literature was consumed: Paper Lantern supplied only
a high-level natural-language summary of each method, with no source code
or internet access to find a reference implementation, and many retrieved
papers had no public code at all. Re-deriving these methods from prose
alone routinely fell short of reported gains, likely because details that
matter in practice---reward shaping, hyperparameters, preprocessing---were
lost in summary. The present comparison cannot determine whether method, implementation fidelity, or another correlated difference caused
the gap.

\begin{figure}[t]
    \centering
    \includegraphics[width=0.8\linewidth]{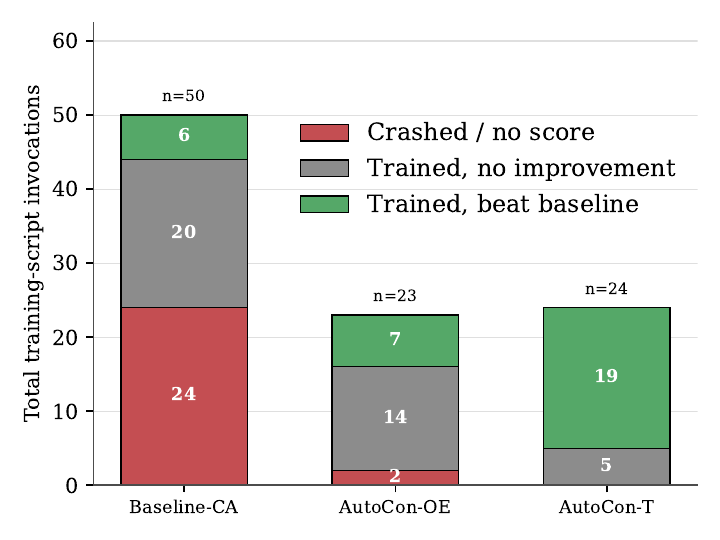}
    \caption{Final outcome of each initiated experiment after any permitted
    repairs: no score, trained without beating the frozen SFT checkpoint, or
    trained and beat the checkpoint.}
    \label{fig:training-outcomes}
\end{figure}

\begin{table}[t]
\centering
\small
\caption{Categorized causes of Baseline-CA (OpenCode) experiment failures
($n=24$).}
\label{tab:crash-causes}
\begin{tabularx}{\linewidth}{p{1.3in} c X}
\toprule
Category & Count & Description \\
\midrule
Agent code bugs           & 5 & Logic errors in the agent's self-written training/evaluation code \\
Tool-level timeouts       & 5 & Commands killed after exceeding execution time limits \\
Wrong data paths          & 5 & Scripts referenced incorrect file locations \\
CUDA/generation instability & 3 & Numerical errors during sampling-based training \\
Silent process failures   & 3 & Training terminated with no error output (likely memory-related) \\
Checkpoint promotion errors & 2 & Failures while saving/promoting a trained checkpoint \\
Missing dependency        & 1 & A required module was not found \\
\bottomrule
\end{tabularx}
\end{table}


\subsection{Reliability and Failure Handling}

Figure~\ref{fig:training-outcomes} reports final experiment outcomes after
any permitted repairs. Baseline-CA failed to produce a score for 24 of its 50
attempted experiments (48\%); Table~\ref{tab:crash-causes} categorizes these
failures. AutoCon-OE ended without a score for 2 of 23 experiments (9\%),
whereas all 24 AutoCon-T experiments produced scores. The two AutoCon-OE
no-score outcomes were not unrepaired implementation errors: both jobs were
still training when the session's wall-clock ceiling expired before a first
checkpoint had been saved.

Notably, 87\% of AutoCon-OE's rounds required a custom implementation even
when the selected method was established (e.g., GRPO, DPO): the Researcher
agent re-derives a bespoke reward or preference-scoring scheme each
round---custom precision/recall proxies, inverse-prevalence weighting,
preference-pair rules, length penalties---rather than reusing a prior
implementation, forcing the Experiment agent to write and debug new reward
code almost every round regardless of the method's maturity. Four of the 20
custom implementations (20\%) raised an error on the first invocation; the
repair loop recovered them within at most two attempts. 


\subsection{Reflection and Diagnostic Behavior}
\begin{table}[t]
\centering
\small
\caption{Thematic categorization of Analyst insights, AutoCon-T vs.\ AutoCon-OE (multi-label).}
\label{tab:insight-themes}
\begin{tabular}{lcc}
\toprule
Theme & AutoCon-T  & AutoCon-OE \\
\midrule
Hyperparameter effect          & 89\% & 69\% \\
Precision/recall length trade-off & 84\% & 56\% \\
Rare-code / class weighting    & 58\% & 81\% \\
MoE routing perturbation       & 42\% & 75\% \\
Val--test generalization gap   & 42\% & 38\% \\
Calibration                    & 16\% & 25\% \\
Reward/proxy misalignment      & 11\% & 19\% \\
Weak/noisy preference signal   & 5\%  & 38\% \\
\bottomrule
\end{tabular}
\end{table}
The Analyst's recommendations diverged sharply by condition, revealing
an exploit-versus-explore asymmetry between the two AutoCon variants.
Under AutoCon-T, every recommendation stayed within the same method,
proposing a specific hyperparameter adjustment in response to the
just-observed outcome (e.g., "stay with GRPO... increase kl\_beta to
0.1")---exploiting a working recipe rather than restarting from
scratch. Under AutoCon-OE, recommendations instead explored a new
method almost every round, even after the current one had demonstrably
worked. 
Since the
two AutoCon variants differed primarily in their method source, this pattern
suggests that literature access encouraged additional exploration within our
setup while leading to limited exploitation of working methods. 

Baseline-CA had no structured reflection step at all. Across the nine
transcripts, the agent produced only 3--5 free-form reflective comments per
multi-hour session, versus a mandatory Analyst insight after every
AutoCon round. When it did comment on a result, the reasoning was comparatively
brief: after a successful ORPO run, its entire reflection
was "We have improved precision\_macro over the SFT baseline. I'll run
a second short pass with slightly higher beta..."---with no discussion
of why the gain occurred or whether it would generalize. AutoCon's Analyst,
reacting to a comparable result, proposed four possible mechanisms: proxy and
length-penalty over-shrinkage, limited negative coverage, perturbed MoE
routing, and missing calibration. 

\section{Discussion and Limitations}

\subsection{What Workflow Control Contributed}
Fully autonomous coding harnesses are well suited to open-ended software
engineering and exploratory research, where unrestricted iteration is often
desirable. Clinical model post-training, however, may be performed in
constrained research environments with a fixed starting checkpoint, target
metric, evaluation protocol, computational budget, and restricted execution
environment. These characteristics make the workflow naturally amenable to
decomposition into stable stages. AutoCon therefore constrains the
\emph{workflow}, rather than the available methods: AutoCon-OE can still
propose and implement literature-derived methods through the same coding
harness as Baseline-CA, while experiment proposal, budget admission,
execution, and diagnosis remain explicitly separated and auditable. Within
this constrained clinical setting, the controlled workflows achieve higher
mean predictive performance, substantially lower LLM-token consumption, and
fewer final no-score experiments than Baseline-CA. Although this comparison
does not isolate the contribution of individual components, the results are
consistent with structuring autonomous post-training as a controlled
workflow improving reliability and resource efficiency without restricting
the method space.

\subsection{Exploration versus Exploitation}
Controlled orchestration also introduced failure modes. The rule-based Planner
substantially underestimated unfamiliar literature-derived methods, including
Cal-DPO by $15.6\times$ on average. Literature access also coincided with more
method switching in AutoCon-OE, even after a method improved the validation
target, whereas AutoCon-T repeatedly refined a working GRPO template. These
observations motivate uncertainty-aware admission rules that reserve budget
for smoke runs and explicitly balance revisiting strong configurations against
trying novel methods all the time.

\subsection{Scope and Limitations}
The study evaluates one private-pretrained model family, one clinical task,
one coding harness, and three independent sessions per target metric. Conditions received equal wall-clock ceilings but
did not consume equal compute: Baseline-CA stopped substantially earlier, so
the comparison captures each system's ability to use the available ceiling,
not equalized training work. Repeated validation queries may also induce
adaptive overfitting despite the held-out test protocol. We do not ablate
individual AutoCon components, vary the time ceiling, evaluate another model
or agent scaffold, or measure downstream clinical utility. Finally, our experiments were conducted exclusively with open-source tools and without unrestricted internet access. Consequently, our findings may not be comparable to autonomous post-training systems operating with full web access or using closed-source agent frameworks (e.g., Claude CLI or Codex).

\section{Conclusion}
We compared template-based, literature-open, and unconstrained autonomous
post-training under a common task, starting checkpoint, evaluator, and
wall-clock ceiling. In this setting, AutoCon-T achieves the highest mean result for every target metric, and both controlled workflows use
substantially fewer LLM tokens and produce fewer final no-score experiments than the coding-agent baseline. The literature-open variant explores more methods but also exposes large planning errors for unfamiliar procedures. These system-level findings support controlled, traceable orchestration as a promising design for resource-bounded autonomous experimentation, while leaving component ablations and evaluation across additional models, tasks, and budgets as the most important next steps.

\section*{Competing Interests}
The authors declare no competing interests.

\bibliography{aaai2027.bib}
\end{document}